\ifdefined\BDRLAnonymous
\else
\documentclass{aifrontiers}
\fi
\usepackage{aifrontiers}
\usepackage{booktabs}
\usepackage{array}
\usepackage{colortbl}
\usepackage{caption}
\usepackage{subcaption}
\usepackage{multirow}
\usepackage{multicol}
\usepackage{float}
\usepackage[section]{placeins}
\usepackage{enumitem}
\usepackage{xspace}
\usepackage{soul}
\usepackage{listings}
\usepackage[export]{adjustbox}
\usepackage{algorithm}
\usepackage{algorithmic}
\usepackage{ulem}


\usepackage[T1]{fontenc}
\usepackage[utf8]{inputenc}

\newcommand{\BDRL}{\textsc{BDRL}\xspace}
\newcommand{\MaxRL}{\textsc{MaxRL}\xspace}
\newcommand{\GRPO}{\textsc{GRPO}\xspace}
\newcommand{\RLOO}{\textsc{RLOO}\xspace}
\newcommand{\RLVR}{\textsc{RLVR}\xspace}

\newcommand{\passat}[1]{\mathrm{pass@}{#1}}

\newcommand{\E}{\mathbb{E}}
\newcommand{\Prob}{\mathbb{P}}
\newcommand{\ind}{\mathbf{1}}

\newcommand{\grad}{\nabla_\theta}

\ifdefined\BDRLAnonymous
\renewcommand{\AIFLogo}{}
\ifdefined\pdfsuppressptexinfo \pdfsuppressptexinfo=-1 \fi
\fi

\begin{document}

\title{Budget-Distribution Reinforcement Learning (BDRL)}

\shorttitle{Budget-Distribution Reinforcement Learning (BDRL)}

\ifdefined\BDRLAnonymous
\author{
  {\bfseries Anonymous Author(s)} \\[0.45em]
  {\normalsize Anonymous Institution}
}
\date{December 09, 2026}
\hypersetup{
  pdftitle={Budget-Distribution Reinforcement Learning (BDRL)},
  pdfauthor={Anonymous},
  pdfcreator={},
  pdfproducer={},
  pdfsubject={},
  pdfkeywords={}
}
\else
\author{
  {\bfseries Xiaomin Li$^{*,\dagger}$, Aakash Goel$^{*}$, Shengjie Ma, Gaurav Mittal, Yu Hu} \\[0.25em]
  {\normalsize Microsoft}\\[0.2em]
  {\normalsize \texttt{xiaominli@matraix.ai, \{aakashgoel, shengjiema, gamit, yuhu\}@microsoft.com}}
}

\date{December 09, 2026}
\hypersetup{
  pdftitle={Budget-Distribution Reinforcement Learning (BDRL)},
  pdfauthor={Xiaomin Li, Aakash Goel, Shengjie Ma, Gaurav Mittal, Yu Hu},
  pdfsubject={}
}
\fi
\renewcommand{\thefootnote}{\fnsymbol{footnote}}

\renewcommand{\weblink}{}
\renewcommand{\foundrylink}{}
\renewcommand{\hflink}{}
\renewcommand{\ghlink}{}

\begin{abstract}
Reinforcement learning from verifiable rewards (RLVR) typically optimizes single-attempt success (\(\passat{1}\)) or likelihood-inspired objectives, yet deployed systems often draw several samples per prompt, and the number varies across requests. We introduce \emph{Budget-Distribution Reinforcement Learning} (\BDRL), which trains for expected success under a specified distribution over test-time sampling budgets. The resulting policy gradient reweights each prompt by its success probability: larger budgets shift learning signal toward hard prompts. \BDRL recovers expected-reward RL, fixed-budget \(\passat{k}\) optimization, and the truncated maximum-likelihood objective of \MaxRL as special cases, and admits an approximate plug-in implementation for existing RLVR pipelines. We compare \BDRL with GRPO and \MaxRL on mathematical reasoning (SmolLM2-360M, Qwen3-1.7B, Qwen3-4B; nine model--benchmark pairs) and code generation (Qwen3.5-9B on LiveCodeBench). GRPO improves \(\passat{1}\) in all nine mathematics pairs but solves fewer problems than the starting model at the largest evaluated budget. In seven pairs, at least one fixed-budget \BDRL policy improves \(\passat{1}\) without this loss of coverage. On Qwen3-4B BeyondAIME, for example, GRPO raises \(\passat{1}\) from 4.0\% to 9.4\% but lowers \(\passat{4096}\) from 65.0\% to 55.0\%, whereas BDRL-K8 reaches a similar \(\passat{1}\) (9.6\%) while raising \(\passat{4096}\) to 83.0\%. In code generation, the budget distribution acts as a dial: a small-budget mixture (1/2/5) attains the highest \(\passat{1}\) (46.0\%), while a larger-budget mixture (8/16/32) trades 4.8 points of \(\passat{1}\) for 5.3 points of \(\passat{128}\). Training on the evaluation budget distribution does not consistently maximize expected success under it, so the training budget distribution is best treated as a tunable design choice in RL post-training.
\end{abstract}

\maketitle
\ifdefined\BDRLAnonymous\else
\footnotetext[1]{Co-first authors.}
\footnotetext[2]{Work done while at Microsoft; now at MatrAIx.}
\fi

% ============================================================
%  1  INTRODUCTION
% ============================================================
\section{Introduction}
\label{sec:intro}

Reinforcement learning from verifiable rewards (\RLVR) has become one of the most effective recipes for improving large language models on reasoning-heavy tasks such as mathematics, coding, theorem proving, and agentic problem solving. In these settings, a model samples a candidate solution, an external verifier returns a binary success signal, and the model is updated using policy-gradient-style reinforcement learning. The dominant objective in this setting is expected reward:
\begin{equation}
J_{\mathrm{RL}}(\theta)
=
\E_{x \sim \rho}
\left[
p_\theta(x)
\right],
\end{equation}
where \(p_\theta(x)\) denotes the probability that the model produces a correct solution for prompt \(x\). This is equivalent to optimizing population \(\passat{1}\). More generally, \(\passat{k}\) is the probability that at least one
of \(k\) independently sampled solutions to the same prompt is correct.

Recent work has argued that expected-reward reinforcement learning is not the only objective naturally associated with correctness-based learning. In particular, Maximum Likelihood Reinforcement Learning (\MaxRL; \citealp{tajwar2026maxrl}) observes that the model induces an implicit likelihood over correctness:
\begin{equation}
J_{\mathrm{ML}}(\theta)
=
\E_{x \sim \rho}
\left[
\log p_\theta(x)
\right].
\end{equation}
The corresponding gradient reweights prompts by \(1/p_\theta(x)\), giving much larger learning signal to low-pass-rate prompts. This provides a principled explanation for why maximum-likelihood-like objectives can preserve diversity and improve high-\(k\) coverage: they focus more on hard prompts than standard \(\passat{1}\)-based RL.

However, maximum likelihood is not necessarily the true deployment objective. In real inference systems, the final utility is rarely defined by either \(\passat{1}\) alone or an infinite-compute likelihood objective. Instead, a user-facing system typically has a finite and heterogeneous sampling budget. A low-latency chat request may receive one sample. A coding task with unit tests may receive several attempts. A high-value math, search, or agentic task may receive dozens of rollouts. For example, OpenAI Codex offers best-of-\(n\) generation of multiple candidate solutions
for a single task \citep{openai2026codexbestofn}, while Gemini 3 Deep Think \citep{google2025gemini3deepthink} and
Grok 4 Heavy \citep{xai2025grok4} use parallel reasoning to explore multiple hypotheses for the same problem.
These systems illustrate the practical use of multiple candidate solutions or reasoning paths at inference time. The sampling budget also changes the relative value of improving different prompts during training. When only one attempt is available, improving the success probability of any prompt by the same amount contributes equally to expected success. With multiple attempts, further improving prompts that are already likely to be solved offers diminishing returns, increasing the relative importance of harder prompts. This motivates incorporating the intended inference regime into the design of RL objectives.

To capture variation in sampling budgets across requests, we model the number of test-time samples as a random variable:
\begin{equation}
K \sim q_{\mathrm{dep}}(K \mid x),
\end{equation}
where the budget distribution may depend on latency constraints, verifier availability, user tier, task importance, cost, or model confidence.

This paper proposes \emph{Budget-Distribution Reinforcement Learning} (\BDRL), a framework for optimizing models under the distribution of inference budgets they actually face at deployment. The core objective is:
\begin{equation}
J_{\BDRL}(\theta)
=
\E_{x \sim \rho}
\E_{K \sim q_{\mathrm{dep}}(K \mid x)}
\left[
\passat{K}(x)
\right],
\label{eq:bdrl-objective-intro}
\end{equation}
where
\begin{equation}
\passat{K}(x)
=
1 - (1-p_\theta(x))^K.
\end{equation}
Thus, \BDRL directly optimizes expected success under a deployment-time sampling policy.

The resulting view unifies several existing objectives. If \(q_{\mathrm{dep}}\) puts all mass on \(K=1\), \BDRL reduces to standard expected-reward RL. If \(q_{\mathrm{dep}}\) puts all mass on a single larger \(k\), it becomes fixed-budget \(\passat{k}\) optimization. If \(q_{\mathrm{dep}}(k)\propto 1/k\) for \(k=1,\ldots,T\) and is zero otherwise, optimizing \BDRL is equivalent to optimizing \MaxRL's truncated maximum likelihood objective at truncation level \(T\) (Section~\ref{sec:comparison-maxrl}).

Below are our main contributions:
\begin{itemize}[leftmargin=1.5em, topsep=4pt, itemsep=3pt]
  \item We introduce \BDRL, a deployment-aligned objective for correctness-based reinforcement learning that optimizes expected \(\passat{K}\) under a budget distribution \(K \sim q_{\mathrm{dep}}(K \mid x)\).
  \item We derive the population-level prompt weighting induced by \BDRL and show that it provides a unified view of \(\passat{1}\) RL, fixed-budget \(\passat{k}\), maximum-likelihood-like objectives, and deployment-aware finite-budget training.
  \item We describe a practical plug-in advantage estimator for existing RLVR pipelines, explicitly separating the population gradient from finite-sample and proximal-update approximations.
  \item We empirically characterize the relationship between RL objectives and inference-time scaling across mathematical reasoning and code generation. Our analysis highlights the role of budget-aware objectives in preserving base-model coverage, controlling the trade-off between single-attempt accuracy and high-budget success, and understanding the limitations of explicit training and inference budget alignment.
\end{itemize}

% ============================================================
%  2  RELATED WORK
% ============================================================
\section{Related Work}
\label{sec:related}

\paragraph{Reinforcement learning from verifiable rewards.}
RLVR trains models using binary or scalar feedback from external verifiers, such as exact-answer checkers, unit tests, theorem checkers, or execution-based evaluators. It is widely used in mathematical reasoning, code generation, and other domains where correctness can be automatically evaluated. Standard methods such as REINFORCE, PPO-style optimization, \RLOO, and Group Relative Policy Optimization (\GRPO; \citealp{shao2024deepseekmath}) typically optimize expected reward or variants with different advantage normalization schemes. Improvements in \(\passat{1}\) need not imply improvements at larger sampling budgets; our coverage measurements do not directly measure textual diversity.

\paragraph{Maximum-likelihood views of correctness-based RL.}
Recent work has connected correctness-based RL to maximum likelihood by observing that a model induces a marginal probability of correctness \(p_\theta(x)\). Optimizing \(\log p_\theta(x)\) gives stronger gradients to prompts with low success probability. \citet{tajwar2026maxrl} show that the maximum-likelihood gradient can be expressed as an infinite harmonic mixture of \(\passat{k}\) gradients:
\begin{equation}
\grad \log p_\theta(x)
=
\sum_{k=1}^{\infty}
\frac{1}{k}
\grad \passat{k}(x).
\end{equation}
This relates additional rollouts to the training objective, rather than only to gradient variance.

\paragraph{Pass@k and test-time scaling.}
In many reasoning domains, performance is evaluated not only by single-sample accuracy but also by \(\passat{k}\), where success means that at least one of \(k\) candidates passes the verifier \citep{chen2021evaluating}. Pass@K Policy Optimization already studies direct fixed-budget objectives and unbiased gradient estimators \citep{walder2025pkpo}. We do not claim to introduce fixed-budget optimization or those estimators. \BDRL considers a specified mixture over budgets, while the implementation evaluated here uses plug-in weights.

% ============================================================
%  3  PRELIMINARIES
% ============================================================
\section{Preliminaries}
\label{sec:preliminaries}

We consider a correctness-based generation problem. Let \(x \sim \rho\) be a prompt sampled from a task distribution. A model with parameters \(\theta\) samples a latent trajectory \(z\) from a policy or generative distribution:
\begin{equation}
z \sim \pi_\theta(\cdot \mid x).
\end{equation}
The trajectory may be a chain-of-thought solution, a program, an action sequence, or a full agent transcript. A deterministic decoding function \(f\) maps the trajectory to a final answer:
\begin{equation}
y = f(z).
\end{equation}
A verifier then checks whether the decoded answer is correct:
\begin{equation}
r(x,z)
=
\ind\{f(z)=y^*(x)\},
\end{equation}
where \(y^*(x)\) is the correct answer under a task-specific equivalence relation.

\paragraph{Pass rate.}
For a fixed prompt \(x\), define the model's single-sample probability of success as:
\begin{equation}
p_\theta(x)
=
\E_{z \sim \pi_\theta(\cdot \mid x)}
\left[
r(x,z)
\right].
\label{eq:single-pass}
\end{equation}
This is the population \(\passat{1}\) probability.

\paragraph{Pass@k.}
If the model samples \(k\) independent trajectories \(z_1,\dots,z_k\), the probability that at least one is correct is:
\begin{equation}
\passat{k}(x)
=
\Prob
\left(
\exists i \in \{1,\dots,k\}
\text{ such that }
r(x,z_i)=1
\right).
\end{equation}
Assuming independent samples from the same policy,
\begin{equation}
\passat{k}(x)
=
1-(1-p_\theta(x))^k.
\label{eq:passatk}
\end{equation}

\paragraph{Standard RL objective.}
Expected-reward RL optimizes:
\begin{equation}
J_{\mathrm{RL}}(\theta)
=
\E_{x \sim \rho}
\left[
p_\theta(x)
\right]
=
\E_{x \sim \rho}
\left[
\passat{1}(x)
\right].
\end{equation}
Its population gradient can be written as:
\begin{equation}
\grad J_{\mathrm{RL}}(\theta)
=
\E_{x \sim \rho}
\left[
\grad p_\theta(x)
\right].
\end{equation}

\paragraph{Maximum-likelihood objective.}
The maximum-likelihood objective over correctness is:
\begin{equation}
J_{\mathrm{ML}}(\theta)
=
\E_{x \sim \rho}
\left[
\log p_\theta(x)
\right],
\end{equation}
with gradient:
\begin{equation}
\grad J_{\mathrm{ML}}(\theta)
=
\E_{x \sim \rho}
\left[
\frac{1}{p_\theta(x)}
\grad p_\theta(x)
\right].
\end{equation}
This objective strongly upweights prompts with small \(p_\theta(x)\).

% ============================================================
%  4  BUDGET-DISTRIBUTION REINFORCEMENT LEARNING
% ============================================================
\section{Budget-Distribution Reinforcement Learning}
\label{sec:bdrl}

\subsection{Deployment Budgets and the Objective}
\label{sec:budget-random-variable}
\label{sec:bdrl-objective}

Let \(q_{\mathrm{dep}}(K\mid x)\) specify the number of independent attempts
available for prompt \(x\). We hold this distribution fixed with respect to
the model parameters. The BDRL objective is expected success under this
budget law:
\begin{equation}
J_{\BDRL}(\theta)
=
\E_{x\sim\rho}\E_{K\sim q_{\mathrm{dep}}(K\mid x)}
\left[1-(1-p_\theta(x))^K\right].
\label{eq:objective-main}
\end{equation}
The distribution may put all its mass on one budget or mix several
budgets. Its role is to specify the sampling budget allocation pattern in inference utility being optimized. For simplicity, the experiments below use prompt-independent, prescribed budget distributions. Interpreting this objective as delivered-answer success assumes that
a correct candidate, when present, can be identified and returned.
Without such a selection mechanism, \(\passat{K}\) measures oracle
candidate-set coverage rather than final-answer accuracy.

\subsection{Difficulty Weighting and Relation to MaxRL}
\label{sec:weight-function}
\label{sec:comparison-maxrl}
\label{sec:passatk-mixture}

Differentiating Equation~\ref{eq:objective-main}, when gradient and
expectation can be exchanged, gives
\begin{equation}
\begin{aligned}
\grad J_{\BDRL}(\theta)
&=\E_x\left[w_{\BDRL}(p_\theta(x);x)\grad p_\theta(x)\right],\\
w_{\BDRL}(p;x)
&=\E_{K\sim q_{\mathrm{dep}}(K\mid x)}
\left[K(1-p)^{K-1}\right].
\end{aligned}
\label{eq:weight-main}
\end{equation}
Thus the budget law determines how improving a prompt's single-attempt
success probability contributes to the objective. For finite-support
laws, the weight remains finite as \(p\) approaches zero, unlike \(1/p\).
Table~\ref{tab:weight-functions} summarizes the population-level distinction.

\begin{table}[!htbp]
\centering
\small
\caption{Population prompt weights in
\(\E_x[w(p_\theta(x))\grad p_\theta(x)]\).
These objective-level identities do not imply that finite-sample training
updates are unbiased.}
\label{tab:weight-functions}
\begin{tabular}{ll}
\toprule
Objective & Weight \(w(p)\) \\
\midrule
Expected reward / \(\passat{1}\) RL & \(1\) \\
Fixed \(\passat{k}\) & \(k(1-p)^{k-1}\) \\
Maximum likelihood & \(1/p\) \\
\BDRL & \(\E_{K\sim q_{\mathrm{dep}}}[K(1-p)^{K-1}]\) \\
\bottomrule
\end{tabular}
\end{table}

The harmonic expansion discussed in Section~\ref{sec:related} expresses
the maximum-likelihood gradient using weights \(1/k\) on
\(\grad\passat{k}\). BDRL instead uses the probabilities
\(q_{\mathrm{dep}}(k\mid x)\):
\begin{equation}
\grad J_{\BDRL}
=\E_x\sum_{k\geq1}q_{\mathrm{dep}}(k\mid x)
\grad\passat{k}(x).
\end{equation}
The infinite harmonic weights cannot be normalized. On the finite support
\(1,\ldots,T\), let \(q_{\mathrm{dep}}(k)=1/(kH_T)\), where
\(H_T=\sum_{k=1}^{T}1/k\). Substituting \(\passat{k}(x)=1-(1-p_\theta(x))^k\)
into the BDRL objective gives
\[
J_{\BDRL}=1+\frac{J_{\MaxRL}^{(T)}}{H_T},
\qquad
J_{\MaxRL}^{(T)}=-\E_x\sum_{k=1}^{T}\frac{(1-p_\theta(x))^k}{k},
\]
where \(J_{\MaxRL}^{(T)}\) is the truncated maximum likelihood objective
of \citet[Eq.~6]{tajwar2026maxrl}, averaged over prompts. Since \(H_T>0\),
the objectives have the same maximizers, and their gradients differ only
by the factor \(1/H_T\).

\subsection{Practical Training Estimator}
\label{sec:estimation}

For \(N\) trajectories sampled for a prompt, let \(r_i\in\{0,1\}\) be the
verifier rewards and \(\bar r=N^{-1}\sum_i r_i\). We construct a practical policy-gradient estimator for BDRL using the centered plug-in advantages
\begin{equation}
\omega(x)=\sum_{k\in\mathcal K}q_{\mathrm{dep}}(k\mid x)
k(1-\bar r(x))^{k-1},
\qquad
A_i^{\BDRL}=\omega(x)\left(r_i-\bar r(x)\right).
\label{eq:advantage-main}
\end{equation}
Here \(\mathcal K\) is the support of the prescribed budget law.
The nominal score-function update is
\begin{equation}
\hat g(x)=\frac{1}{N}\sum_{i=1}^{N}
A_i^{\BDRL}\grad\log\pi_\theta(z_i\mid x).
\end{equation}
GRPO divides centered rewards by the group's empirical standard deviation.
BDRL instead uses the budget-induced weight. MaxRL uses centered
rewards divided by the group mean plus \(10^{-6}\) in the released
implementation used here. All are applied within the same trainer for
each study.

\begin{algorithm}[!htbp]
\caption{BDRL plug-in advantage computation}
\label{alg:bdrl}
\begin{algorithmic}[1]
\REQUIRE Prompts \(B\), policy \(\pi_\theta\), training rollouts per prompt
\(N\), finite-support law \(q_{\mathrm{dep}}\)
\FOR{each \(x\in B\)}
    \STATE Sample \(z_1,\ldots,z_N\sim\pi_\theta(\cdot\mid x)\) and obtain rewards \(r_1,\ldots,r_N\)
    \STATE Compute \(\bar r(x)\leftarrow N^{-1}\sum_i r_i\)
    \STATE Compute \(\omega(x)\leftarrow\sum_{k\in\mathcal K}q_{\mathrm{dep}}(k\mid x)k(1-\bar r(x))^{k-1}\)
    \STATE Set \(A_i^{\BDRL}\leftarrow\omega(x)(r_i-\bar r(x))\) for each rollout \(i\)
\ENDFOR
\RETURN Advantages for the trainer's clipped proximal update
\end{algorithmic}
\end{algorithm}

This is a biased finite-sample approximation: the nonlinear weight and
the centered rewards use the same group, and the trainer further applies
a clipped proximal loss. Groups with identical rewards have zero centered
advantage. We distinguish the population objective from this practical
update throughout. Appendix~\ref{app:derivations} gives the derivation and
estimator details, including a leave-one-out variant that was not used
in the experiments.

\subsection{Choosing the Budget Distribution}
\label{sec:choosing-budget}

BDRL takes a prescribed budget distribution as input; it does not
discover an optimal distribution. Its contribution is to make the
desired attempt-budget weighting explicit in the training objective,
rather than inherit prompt weighting from a likelihood objective.
The deployment budget law defines the utility of interest, while
the law used for training can be treated as a hyperparameter.
Different training laws should therefore be compared under the same
deployment utility. The best training law may depend on the model
and domain; matching the deployment law does not guarantee the
best outcome after practical, finite-sample training. We use illustrative sampling-budget distributions that are independent
of the prompt, so \(q_{\mathrm{dep}}(K\mid x)=q_{\mathrm{dep}}(K)\).
We prescribe these distributions for demonstration purposes; in real applications,
the budget distribution can be estimated from production traffic.

We consider two forms: a fixed budget and a mixture of budgets.
A fixed budget assigns all probability to \(K=k_0\), recovering
fixed-budget \(\passat{k_0}\) optimization. A mixture assigns probabilities
to a finite set of attempt counts, forming a categorical distribution
over sampling budgets. Our illustrative mixture assigns progressively
less probability to larger budgets, representing a setting in which
most requests receive few attempts and fewer receive additional attempts.
The exact budgets and probabilities are specified in
Section~\ref{sec:experiments}.

\section{Results}
\label{sec:experiments}
\subsection{Experimental Setup and Metrics}
For mathematics, we train SmolLM2-360M-Instruct on GSM8K and evaluate
on GSM8K-Platinum at update 1500. We train Qwen3-1.7B-Base and Qwen3-4B-Base
on POLARIS-53K and evaluate both at update 1000 on AIME 2025,
BeyondAIME, MATH-500 and Minerva. Across these nine model--benchmark pairs,
we compare six policies: Base, GRPO, MaxRL, two fixed-budget
BDRL policies and a BDRL mixture. The fixed training budgets are 64 and 128
attempts for SmolLM2 and 8 and 16 for Qwen3. The mixture uses
\begin{equation}
q_{\mathrm{dep}}(1)=0.5,\qquad
q_{\mathrm{dep}}(2)=0.3,\qquad
q_{\mathrm{dep}}(5)=0.2.
\label{eq:studied-budget-law}
\end{equation}
For coding, we train Qwen3.5-9B-Base on 2,048 TACO problems and evaluate
on a held-out LiveCodeBench v6 cohort. We compare eight policies: Base,
GRPO, MaxRL, BDRL-K64 and four BDRL mixtures. One mixture uses
Equation~\ref{eq:studied-budget-law}; the other three assign equal probability
to the budgets in \(\{8,16\}\), \(\{16,32\}\) and \(\{8,16,32\}\),
respectively. We evaluate all trained coding policies at update 256.

All training runs use random seed 2.
All scores use the finite-pool estimator in
Appendix~\ref{app:experimental-setup}, never extrapolating beyond the
available samples. The primary results report \(\passat{k}\): success
within \(k\) attempts, evaluated separately at each listed budget.
For every policy, \(U=0.5\,\passat{1}+0.3\,\passat{2}+0.2\,\passat{5}\)
reports expected success under the same 1/2/5 budget law
(Equation~\ref{eq:studied-budget-law}). We compute \(U\) from the unrounded
finite-pool estimates before rounding for display.
Bold and underlining mark the highest and
second-highest distinct displayed scores within each benchmark and metric;
ties share the same marking.

\subsection{Empirical Results}

\paragraph{SmolLM2 mathematics.}
Table~\ref{tab:gsm-results} shows the trade-off directly.
At 128 attempts, BDRL-K64 and BDRL-K128 reach 88.61\% and 87.17\%,
versus 60.80\% for MaxRL and 76.50\% for Base.
At eight attempts, BDRL-K64 scores 53.66\%, versus 45.39\% for MaxRL.
These gains do not extend to single-answer
accuracy: BDRL-K64 scores 19.33\% at \(k=1\), below MaxRL's 30.94\%.
In \(\passat{n}\), \(n\) denotes the total number of evaluation samples
generated per problem; \(n=1024\) for this dataset.

\begin{table}[!htbp]
\centering
\small
\setlength{\tabcolsep}{4pt}
\caption{SmolLM2-360M-Instruct mathematics success (\%).
Base has no added RL; trained policies are evaluated at update 1500.
Every column uses the same 1209-question, 1024-answer-per-question pools.
K64/K128 are objective budgets,
not evaluation-column labels.}
\label{tab:gsm-results}
\begin{tabular}{lrrrrrrrr}
\toprule
Method & \(\passat{1}\) & \(\passat{2}\) & \(\passat{4}\) & \(\passat{8}\) & \(\passat{16}\) & \(\passat{128}\) & \(\passat{n}\) & \(U\) \\
\midrule
\multicolumn{9}{l}{\textbf{GSM8K-Platinum} (\(n=1024\))} \\
Base & 6.84 & 12.02 & 19.70 & 29.84 & 41.75 & 76.50 & 94.46 & 11.57 \\
\GRPO & 30.35 & 33.38 & 36.19 & 38.78 & 41.14 & 46.79 & 51.03 & 32.60 \\
\MaxRL & \textbf{30.94} & \textbf{35.95} & \underline{40.76} & 45.39 & 49.79 & 60.80 & 67.74 & \textbf{34.71} \\
BDRL-K64 & 19.33 & 29.55 & \textbf{41.39} & \textbf{53.66} & \textbf{65.26} & \textbf{88.61} & \textbf{96.44} & 27.60 \\
BDRL-K128 & 15.82 & 24.69 & 35.61 & \underline{47.78} & \underline{60.18} & \underline{87.17} & \underline{96.28} & 23.20 \\
BDRL mixture & \underline{30.90} & \underline{34.41} & 37.82 & 41.00 & 43.87 & 50.58 & 55.75 & \underline{33.55} \\
\bottomrule
\end{tabular}

\end{table}

\paragraph{Qwen3 mathematics.}
Tables~\ref{tab:qwen4b-results} and \ref{tab:qwen17b-results} report
each model on all four benchmarks.
At the target budgets, Qwen3-4B AIME results are mixed:
BDRL-K8 scores 35.29\% at \(k=8\), below MaxRL's 37.45\%, whereas
BDRL-K16 scores 45.30\% at \(k=16\), above MaxRL's 43.63\%.
On BeyondAIME the corresponding comparisons are 25.98\% versus 23.05\%
and 32.88\% versus 27.91\%. On Qwen3-1.7B BeyondAIME, BDRL-K16
scores 9.11\% at eight attempts and 13.65\% at its target of 16 attempts,
versus MaxRL's 8.99\% and 13.56\%. Rankings can also differ from the
Base reference: on Qwen3-1.7B AIME at 4096 attempts, Base reaches 80.00\%,
above all trained policies.
Thus fixed-budget BDRL improves observed success in several comparisons,
but the advantage depends on the model, benchmark and attempt budget.
Appendix~\ref{app:math-results} provides the full \(\passat{k}\) curves,
showing how performance changes with the number of attempts.

\begin{table}[!htbp]
\centering
\small
\setlength{\tabcolsep}{4pt}
\caption{Qwen3-4B-Base mathematics success (\%). Base has no added RL;
trained policies are update 1000. For \(\passat{n}\), \(n=4096\)
for AIME/BeyondAIME and \(2048\) for MATH-500/Minerva.
Full MATH-500 retains the two disclosed training overlaps.}
\label{tab:qwen4b-results}
\begin{tabular}{lrrrrrrrr}
\toprule
Method & \(\passat{1}\) & \(\passat{2}\) & \(\passat{4}\) & \(\passat{8}\) & \(\passat{16}\) & \(\passat{128}\) & \(\passat{n}\) & \(U\) \\
\midrule
\multicolumn{9}{l}{\textbf{AIME 2025} (\(n=4096\))} \\
Base & 7.00 & 11.96 & 18.41 & 25.22 & 31.64 & 47.88 & 76.67 & 11.21 \\
\GRPO & 18.54 & 22.54 & 26.65 & 31.07 & 35.36 & 45.62 & 66.67 & 21.64 \\
\MaxRL & \textbf{20.82} & \textbf{25.99} & \underline{31.42} & \underline{37.45} & \underline{43.63} & 63.06 & \underline{83.33} & \textbf{24.87} \\
BDRL-K8 & 19.03 & 24.23 & 29.48 & 35.29 & 42.41 & \textbf{68.76} & \textbf{90.00} & 23.04 \\
BDRL-K16 & \underline{19.31} & \underline{25.38} & \textbf{31.52} & \textbf{38.22} & \textbf{45.30} & \underline{68.73} & \underline{83.33} & \underline{23.99} \\
BDRL mixture & 17.49 & 22.33 & 26.67 & 30.30 & 33.94 & 48.51 & 73.33 & 21.03 \\
\midrule
\multicolumn{9}{l}{\textbf{BeyondAIME} (\(n=4096\))} \\
Base & 4.00 & 6.18 & 8.60 & 11.24 & 14.51 & 30.19 & 65.00 & 5.74 \\
\GRPO & 9.42 & 12.95 & 16.33 & 19.37 & 22.49 & 35.51 & 55.00 & 12.06 \\
\MaxRL & \underline{9.54} & \underline{13.84} & 18.44 & 23.05 & 27.91 & 47.39 & 75.00 & \underline{12.91} \\
BDRL-K8 & \textbf{9.59} & \textbf{14.46} & \textbf{20.10} & \underline{25.98} & \underline{31.92} & \underline{54.55} & \underline{83.00} & \textbf{13.53} \\
BDRL-K16 & 8.91 & 13.66 & \underline{19.55} & \textbf{26.16} & \textbf{32.88} & \textbf{55.81} & \textbf{87.00} & 12.88 \\
BDRL mixture & 8.23 & 12.30 & 16.72 & 21.13 & 25.38 & 36.84 & 63.00 & 11.43 \\
\midrule
\multicolumn{9}{l}{\textbf{MATH-500} (\(n=2048\))} \\
Base & 67.59 & 78.87 & 85.39 & 89.47 & 92.30 & 96.80 & 99.00 & 74.83 \\
\GRPO & \textbf{85.58} & 89.12 & 91.32 & 92.76 & 93.88 & 96.74 & 98.80 & 87.89 \\
\MaxRL & \underline{85.45} & \underline{89.93} & 92.66 & 94.26 & 95.40 & 97.77 & 98.80 & \textbf{88.35} \\
BDRL-K8 & 84.72 & \textbf{90.15} & \textbf{93.24} & \textbf{95.16} & \textbf{96.46} & \underline{98.48} & \underline{99.40} & \underline{88.20} \\
BDRL-K16 & 84.42 & 89.71 & \underline{92.74} & \underline{94.70} & \underline{96.10} & \textbf{98.60} & \textbf{99.80} & 87.81 \\
BDRL mixture & 84.61 & 88.44 & 90.92 & 92.59 & 93.78 & 96.56 & 98.60 & 87.14 \\
\midrule
\multicolumn{9}{l}{\textbf{Minerva} (\(n=2048\))} \\
Base & 26.01 & 34.39 & 42.19 & 48.96 & 54.29 & 64.44 & 70.22 & 32.22 \\
\GRPO & \underline{41.28} & 46.04 & 49.95 & 53.14 & 55.72 & 61.52 & 65.81 & 44.66 \\
\MaxRL & \textbf{41.61} & 47.21 & 51.77 & 55.45 & 58.58 & 64.69 & 69.49 & \underline{45.57} \\
BDRL-K8 & 41.15 & \textbf{47.52} & \underline{52.77} & \underline{57.18} & \textbf{60.72} & \underline{66.73} & \textbf{73.53} & \textbf{45.69} \\
BDRL-K16 & 40.20 & \underline{47.48} & \textbf{53.06} & \textbf{57.22} & \underline{60.44} & \textbf{66.81} & \underline{72.79} & 45.25 \\
BDRL mixture & 40.80 & 46.30 & 51.04 & 54.97 & 58.10 & 64.12 & 69.85 & 44.77 \\
\bottomrule
\end{tabular}

\end{table}

\begin{table}[!htbp]
\centering
\small
\setlength{\tabcolsep}{4pt}
\caption{Qwen3-1.7B-Base mathematics success (\%). Base has no added RL;
trained policies are update 1000. Pool sizes and overlap caveats match
Table~\ref{tab:qwen4b-results}. Unsupported budgets beyond \(n\)
are not reported.}
\label{tab:qwen17b-results}
\begin{tabular}{lrrrrrrrr}
\toprule
Method & \(\passat{1}\) & \(\passat{2}\) & \(\passat{4}\) & \(\passat{8}\) & \(\passat{16}\) & \(\passat{128}\) & \(\passat{n}\) & \(U\) \\
\midrule
\multicolumn{9}{l}{\textbf{AIME 2025} (\(n=4096\))} \\
Base & 3.14 & 5.69 & 9.66 & 15.13 & 21.81 & 41.87 & \textbf{80.00} & 5.53 \\
\GRPO & 6.81 & 9.68 & 13.07 & 16.84 & 21.24 & 37.68 & 60.00 & 9.16 \\
\MaxRL & \textbf{8.19} & \textbf{11.81} & \textbf{16.02} & \textbf{21.09} & \textbf{27.26} & 45.04 & 70.00 & \textbf{11.15} \\
BDRL-K8 & \underline{7.07} & \underline{10.43} & \underline{14.82} & 20.02 & 25.96 & \underline{46.38} & 66.67 & \underline{9.95} \\
BDRL-K16 & 6.24 & 9.91 & 14.60 & \underline{20.34} & \underline{27.07} & \textbf{49.25} & \underline{73.33} & 9.36 \\
BDRL mixture & 6.75 & 9.85 & 14.01 & 18.91 & 24.11 & 42.36 & 66.67 & 9.44 \\
\midrule
\multicolumn{9}{l}{\textbf{BeyondAIME} (\(n=4096\))} \\
Base & 1.21 & 2.21 & 3.77 & 5.91 & 8.64 & 23.24 & 63.00 & 2.15 \\
\GRPO & \textbf{2.00} & \textbf{3.45} & \underline{5.47} & 7.97 & 10.81 & 21.11 & 45.00 & \textbf{3.28} \\
\MaxRL & 1.65 & 3.08 & \underline{5.47} & \underline{8.99} & \underline{13.56} & \underline{33.52} & \underline{69.00} & 3.05 \\
BDRL-K8 & 1.56 & 2.94 & 5.29 & 8.80 & 13.32 & 33.14 & 68.00 & 2.92 \\
BDRL-K16 & \underline{1.66} & \underline{3.12} & \textbf{5.55} & \textbf{9.11} & \textbf{13.65} & \textbf{34.37} & \textbf{75.00} & \underline{3.08} \\
BDRL mixture & 1.50 & 2.78 & 4.86 & 7.78 & 11.32 & 26.33 & 55.00 & 2.73 \\
\midrule
\multicolumn{9}{l}{\textbf{MATH-500} (\(n=2048\))} \\
Base & 57.10 & 68.13 & 76.35 & 82.59 & 87.20 & 94.77 & \textbf{99.00} & 64.70 \\
\GRPO & \textbf{73.56} & 80.15 & 84.77 & 88.13 & 90.53 & 94.31 & 96.20 & \underline{78.02} \\
\MaxRL & 72.52 & \underline{80.49} & \textbf{85.82} & \textbf{89.43} & \textbf{91.97} & \underline{95.94} & \underline{98.40} & 77.83 \\
BDRL-K8 & 71.07 & 79.57 & 85.31 & \underline{89.07} & 91.60 & 95.75 & 98.20 & 76.75 \\
BDRL-K16 & 69.56 & 78.41 & 84.51 & 88.78 & \underline{91.73} & \textbf{96.52} & \textbf{99.00} & 75.51 \\
BDRL mixture & \underline{73.47} & \textbf{80.58} & \underline{85.46} & 88.93 & 91.32 & 94.67 & 97.20 & \textbf{78.25} \\
\midrule
\multicolumn{9}{l}{\textbf{Minerva} (\(n=2048\))} \\
Base & 20.80 & 28.73 & 36.28 & 42.81 & 48.25 & 60.85 & \textbf{69.85} & 26.72 \\
\GRPO & \textbf{33.27} & \textbf{39.22} & \textbf{44.34} & \underline{48.93} & 52.90 & 61.24 & 66.91 & \textbf{37.57} \\
\MaxRL & 31.49 & \underline{37.94} & 43.68 & \underline{48.93} & \underline{53.38} & \underline{62.42} & 68.01 & \underline{36.21} \\
BDRL-K8 & 30.07 & 37.38 & \underline{43.72} & \textbf{49.15} & \textbf{53.71} & \textbf{62.65} & \underline{69.49} & 35.36 \\
BDRL-K16 & 29.55 & 36.64 & 42.71 & 47.98 & 52.65 & 62.28 & 68.38 & 34.66 \\
BDRL mixture & \underline{31.61} & 37.86 & 43.25 & 48.14 & 52.41 & 61.50 & 68.75 & 36.14 \\
\bottomrule
\end{tabular}

\end{table}

\paragraph{Coding.}
\label{sec:lcb-results}
Across 131 LiveCodeBench problems with 128 programs per problem and policy,
the 1/2/5 mixture achieves the highest observed \(\passat{1}\) (46.03\%;
Table~\ref{tab:lcb-summary}).
All three mixtures trained on larger budgets score lower at \(\passat{1}\)
but higher at \(\passat{64}\) and \(\passat{128}\) than the 1/2/5 mixture.
For example, the 8/16/32 mixture scores 41.19\% at one attempt and 70.23\%
at 128 attempts, compared with 46.03\% and 64.89\% for the 1/2/5 mixture.
MaxRL and fixed-budget BDRL-K64 tie for the highest \(\passat{128}\) (71.76\%).
Under the 1/2/5 budget law, the corresponding mixture scores 48.70\% versus
48.75\% for MaxRL. Appendix~\ref{app:coding-results} reports a finer
sweep over attempt counts for the five policies in Table~\ref{tab:lcb-results}.

\begin{table}[!htbp]
\centering
\small
\caption{LiveCodeBench success (\%). Each \(\passat{k}\) column reports
success within \(k\) attempts. Parentheses list training budgets:
the 1/2/5 mixture uses probabilities 50/30/20\%, and the other mixtures
weight their listed budgets equally. For all policies,
\(U=0.5\,\passat{1}+0.3\,\passat{2}+0.2\,\passat{5}\).}
\label{tab:lcb-summary}
\begin{tabular}{lrrrrr}
\toprule
Method & \(\passat{1}\) & \(\passat{8}\) & \(\passat{64}\) & \(\passat{128}\) & \(U\) \\
\midrule
Base & 27.80 & 35.85 & 41.87 & 45.04 & 30.25 \\
GRPO & \underline{44.08} & 53.71 & 60.40 & 63.36 & 46.82 \\
MaxRL & 43.99 & \textbf{59.38} & \textbf{68.88} & \textbf{71.76} & \textbf{48.75} \\
BDRL-K64 & 39.80 & 56.40 & \underline{68.15} & \textbf{71.76} & 44.65 \\
BDRL-Mixture (1/2/5) & \textbf{46.03} & 55.54 & 62.80 & 64.89 & \underline{48.70} \\
BDRL-Mixture (8/16) & 41.11 & 56.29 & 64.58 & 66.41 & 45.66 \\
BDRL-Mixture (16/32) & 39.29 & 55.51 & 66.91 & 69.47 & 43.97 \\
BDRL-Mixture (8/16/32) & 41.19 & \underline{57.32} & 67.35 & \underline{70.23} & 45.83 \\
\bottomrule
\end{tabular}

\end{table}

\subsection{Discussion}

\textbf{Preserving base-model coverage.} Across all nine mathematics model–benchmark pairs, GRPO improves pass@1 over the base model but reduces coverage at the largest evaluated sampling budget. In contrast, at least one of the two fixed-budget BDRL policies preserves or improves base-model coverage in seven of these nine settings, while also improving pass@1.
This pattern is consistent with the prompt weights in
Section~\ref{sec:comparison-maxrl}: larger target budgets place more weight
on improving hard prompts relative to prompts the model already solves
reliably.
\textit{This suggests that budget-aware objectives can offer a way to improve single-attempt accuracy while mitigating the loss of high-budget coverage associated with RL post-training.}

\textbf{Comparing budget mixtures.} The 8/16/32 mixture has a lower
mean objective budget than the 16/32 mixture (18.67 versus 24),
yet achieves higher observed success at every evaluation budget
reported in Table~\ref{tab:lcb-summary}. This comparison changes both
the mean and the shape of the budget distribution, so it does not
isolate the effect of distribution shape beyond the mean.
The objective budgets determine the training weights, not the
number of rollouts generated per training prompt.

\textbf{Matching training and deployment budgets.} Across the nine mathematics model--benchmark pairs
(Tables~\ref{tab:gsm-results}--\ref{tab:qwen17b-results}), the 1/2/5
mixture has the highest observed \(U\) only on Qwen3-1.7B MATH-500
(78.25\% versus 78.02\% for GRPO). It trails MaxRL on all four Qwen3-4B
benchmarks, including AIME 2025 (21.03\% versus 24.87\%). Thus training
under the evaluation budget law does not consistently yield the highest
observed success under that law. \textit{These results motivate treating the training budget distribution as a tunable hyperparameter, while using the deployment budget distribution to guide evaluation and model selection.}

\section{Limitations}
\label{sec:limitations}

\paragraph{High-budget coverage does not establish a target-budget gain.}
On Qwen3-4B AIME, BDRL-K8 trails MaxRL at its training target of eight
attempts (35.29\% versus 37.45\%) but leads at 4096 attempts (90.00\%
versus 83.33\%). The latter comparison shows that BDRL-K8 solved more
problems at least once in the evaluation pool; it does not show better
performance at eight attempts or explain why coverage changed.

\paragraph{These comparisons do not isolate an objective-only effect.}
The studies compare practical training recipes, not controlled ablations.
Training hardware and execution differ across some arms, full GPU-hours
are unavailable, and our MaxRL setup is not a matched reproduction of
the reference paper. Training-termination records for the SmolLM2 mixture are unavailable,
and training records for the first 64 coding updates of MaxRL and BDRL-K64
are incomplete; the evaluated final models are fixed.
Appendices~\ref{app:experimental-setup} and \ref{sec:paper-reconciliation}
retain the configurations and reference-paper comparison.
We do not claim equal-compute efficiency or state-of-the-art performance.

\paragraph{Uncertainty and evaluation scope.}
We train each policy once, so we cannot estimate variation across training
seeds. For selected AIME 2025 and LiveCodeBench comparisons, we resample
evaluation problems to estimate confidence intervals for the difference
in scores (Appendices~\ref{sec:crossovers} and \ref{app:paired-intervals}).
On AIME 2025, the observed leads
over MaxRL at four and 24 attempts are small relative to that uncertainty
across the 30 questions.
Full MATH-500 contains two disclosed training overlaps.
Original mathematics grades were not independently rechecked, and pool
duplication checks cannot prove independent random streams.
Coding truncation further limits interpretation.

\paragraph{Objective alignment is not a demonstrated deployment gain.}
The formulation assumes a specified budget law, independent samples and
binary verifier rewards. In the mathematics experiments, training uses
temperature \(1.0\), whereas evaluation uses temperature \(0.6\).
Because success probabilities depend on the sampling policy,
matching the budget distributions alone does not establish exact
alignment with the evaluated objective. The biased plug-in update need not optimize
the population objective exactly, and changing deployment budgets may
invalidate the chosen law. No learned-budget, prompt-dependent or
cost-adaptive deployment study was performed. These limits, discussed
further in Appendix~\ref{app:limitations}, preclude a general claim that
matching the deployment budget improves performance.

\section{Conclusion}
\label{sec:conclusion}

We formulated BDRL as expected success under a specified attempt-budget
distribution and evaluated a practical plug-in implementation across
SmolLM2 and Qwen mathematics and coding comparisons. Fixed-budget BDRL policies
can outperform our RL baselines when many attempts are available, but may
underperform in \(\passat{1}\) or expected success under the illustrative budget
mixture, depending on the model and benchmark. Budget-aware objectives can change the trade-off between single-attempt accuracy and high-budget coverage. Matching the training and evaluation distributions did not consistently yield the best policy, so the choice of training distribution remains empirical.

\clearpage
\bibliographystyle{plainnat}
\bibliography{references}

\clearpage
\appendix
% ============================================================
%  APPENDIX CONTENTS
% ============================================================
\makeatletter
\let\agentlensorigsection\section
\let\agentlensorigsubsection\subsection
\RenewDocumentCommand{\section}{s o m}{%
  \IfBooleanTF{#1}
    {\agentlensorigsection*{#3}}%
    {%
      \IfNoValueTF{#2}{\agentlensorigsection{#3}}{\agentlensorigsection[#2]{#3}}%
      \addcontentsline{atoc}{section}{\protect\numberline{\thesection}\IfNoValueTF{#2}{#3}{#2}}%
    }%
}
\RenewDocumentCommand{\subsection}{s o m}{%
  \IfBooleanTF{#1}
    {\agentlensorigsubsection*{#3}}%
    {%
      \IfNoValueTF{#2}{\agentlensorigsubsection{#3}}{\agentlensorigsubsection[#2]{#3}}%
      \addcontentsline{atoc}{subsection}{\protect\numberline{\thesubsection}\IfNoValueTF{#2}{#3}{#2}}%
    }%
}
\newcommand{\agentlensappendixtocentry}[4]{%
  \par
  \addvspace{#1}%
  \noindent
  \begingroup
    \parindent=0pt
    \rightskip=0pt plus 1fil
    \parfillskip=0pt
    \leavevmode
    \hspace*{#2}{#3}%
    \nobreak\leaders\hbox to 0.65em{\hss.\hss}\hfill
    \nobreak\hb@xt@ 2.5em{\hfil\color{black}#4}\par
  \endgroup
}
\newcommand{\agentlensappendixsectiontoc}[2]{%
  \begingroup
  \def\numberline##1{\makebox[1.8em][l]{##1}}%
  \agentlensappendixtocentry{0.12em}{0pt}{\bfseries #1}{#2}%
  \endgroup
}
\newcommand{\agentlensappendixsubsectiontoc}[2]{%
  \begingroup
  \def\numberline##1{\makebox[3.2em][l]{##1}}%
  \agentlensappendixtocentry{-0.10em}{2.2em}{#1}{#2}%
  \endgroup
}
\makeatother

% Tighter appendix float spacing keeps figures close without leaving large gaps.
\setlength{\textfloatsep}{8pt plus 2pt minus 2pt}
\setlength{\floatsep}{6pt plus 2pt minus 2pt}
\setlength{\intextsep}{6pt plus 2pt minus 2pt}

\noindent\begin{minipage}{\linewidth}
\section*{Appendix}

{\bfseries Table of Contents\par}
\nobreak\vspace{0.7em}
\hrule height 0.5pt
\nobreak\vspace{0.35em}

{
\setcounter{tocdepth}{2}
\makeatletter
\begingroup
\let\l@section\agentlensappendixsectiontoc
\let\l@subsection\agentlensappendixsubsectiontoc
\@starttoc{atoc}
\endgroup
\makeatother
}
\end{minipage}\par

\section{Derivations and Estimator Details}
\label{app:derivations}

\subsection{Gradient of Pass@k}

For a fixed prompt \(x\), let \(p=p_\theta(x)\). The probability that at least one out of \(k\) independent samples is correct is:
\begin{equation}
\passat{k}(x)
=
1-(1-p)^k.
\end{equation}
Differentiating with respect to \(\theta\):
\begin{align}
\grad \passat{k}(x)
&=
-\grad (1-p)^k \\
&=
-k(1-p)^{k-1}\grad(1-p) \\
&=
k(1-p)^{k-1}\grad p.
\end{align}
Therefore, the fixed-\(k\) prompt weighting function is:
\begin{equation}
w_k(p)
=
k(1-p)^{k-1}.
\end{equation}

\subsection{Gradient of the BDRL Objective}

The \BDRL objective is:
\begin{equation}
J_{\BDRL}(\theta)
=
\E_x
\E_{K\sim q_{\mathrm{dep}}(K\mid x)}
[
1-(1-p_\theta(x))^K
].
\end{equation}
Assuming we can exchange gradient and expectation:
\begin{align}
\grad J_{\BDRL}(\theta)
&=
\E_x
\E_{K\sim q_{\mathrm{dep}}(K\mid x)}
\left[
K(1-p_\theta(x))^{K-1}\grad p_\theta(x)
\right] \\
&=
\E_x
\left[
\left(
\E_{K\sim q_{\mathrm{dep}}(K\mid x)}
[
K(1-p_\theta(x))^{K-1}
]
\right)
\grad p_\theta(x)
\right].
\end{align}
Thus:
\begin{equation}
w_{\BDRL}(p;x)
=
\E_{K\sim q_{\mathrm{dep}}(K\mid x)}
[
K(1-p)^{K-1}
].
\end{equation}

\subsection{Policy-Gradient Identity}

Recall:
\begin{equation}
p_\theta(x)
=
\E_{z\sim\pi_\theta(\cdot\mid x)}
[
r(x,z)
].
\end{equation}
Using the score-function identity:
\begin{align}
\grad p_\theta(x)
&=
\grad
\int
\pi_\theta(z\mid x)r(x,z)dz \\
&=
\int
\grad \pi_\theta(z\mid x)r(x,z)dz \\
&=
\int
\pi_\theta(z\mid x)
\grad \log \pi_\theta(z\mid x)
r(x,z)dz \\
&=
\E_{z\sim\pi_\theta(\cdot\mid x)}
[
r(x,z)\grad \log \pi_\theta(z\mid x)
].
\end{align}
Substituting this into the \BDRL gradient gives the policy-gradient form used in the main text.

\subsection{Maximum-Likelihood Expansion}

For \(0<p\leq1\), the logarithmic series is
\begin{equation}
\log p=-\sum_{k=1}^{\infty}\frac{(1-p)^k}{k}.
\end{equation}
Differentiating gives the harmonic pass@k gradient expansion used in the
main text:
\begin{equation}
\grad\log p=\sum_{k=1}^{\infty}\frac{1}{k}\grad\passat{k}.
\end{equation}
The corresponding finite-\(T\) approximation uses
\(\sum_{k=1}^{T}k^{-1}\grad\passat{k}\).
These weights arise from the likelihood objective; they are not the
probabilities of a normalized deployment budget law.

\subsection{Finite-Sample Gradient Estimators}
\label{app:estimators}

We now derive practical estimators for \BDRL. For a prompt \(x\), suppose we sample \(N\) trajectories:
\begin{equation}
z_1,\dots,z_N \sim \pi_\theta(\cdot \mid x),
\end{equation}
with binary rewards:
\begin{equation}
r_i = r(x,z_i) \in \{0,1\},
\end{equation}
and score functions:
\begin{equation}
S_i = \grad \log \pi_\theta(z_i \mid x).
\end{equation}

\subsubsection{Fixed-Budget Pass@k Gradient Estimator}

For a fixed budget \(k\), the \(\passat{k}\) objective is:
\begin{equation}
J_k(\theta;x)
=
1-(1-p_\theta(x))^k.
\end{equation}
Its gradient is:
\begin{equation}
\grad J_k(\theta;x)
=
k(1-p_\theta(x))^{k-1}\grad p_\theta(x).
\end{equation}
Using the likelihood-ratio identity,
\begin{equation}
\grad p_\theta(x)
=
\E_{z\sim\pi_\theta}
\left[
r(x,z)\grad \log \pi_\theta(z\mid x)
\right].
\end{equation}
Therefore,
\begin{equation}
\grad J_k(\theta;x)
=
k(1-p_\theta(x))^{k-1}
\E_{z\sim\pi_\theta}
\left[
r(x,z)\grad \log \pi_\theta(z\mid x)
\right].
\label{eq:fixed-k-gradient}
\end{equation}

In practice, \(p_\theta(x)\) is unknown and must be estimated from rollouts. Let:
\begin{equation}
\hat{p}(x)
=
\frac{1}{N}\sum_{i=1}^{N}r_i.
\end{equation}
A plug-in estimator for Equation~\ref{eq:fixed-k-gradient} is:
\begin{equation}
\hat{g}_k(x)
=
k(1-\hat{p}(x))^{k-1}
\left[
\frac{1}{N}\sum_{i=1}^{N}r_i S_i
\right].
\label{eq:plugin-fixed-k}
\end{equation}
This is a plug-in approximation to the \(\passat{k}\)-induced prompt weighting. It is generally biased at finite \(N\): the nonlinear weight is estimated from, and correlated with, the same sampled rewards.

\subsubsection{Budget-Distribution Gradient Estimator}

For \BDRL, the population gradient for a prompt \(x\) is:
\begin{equation}
\grad J_{\BDRL}(\theta;x)
=
w_{\BDRL}(p_\theta(x);x)
\grad p_\theta(x),
\end{equation}
where
\begin{equation}
w_{\BDRL}(p_\theta(x);x)
=
\E_{K\sim q_{\mathrm{dep}}(K\mid x)}
\left[
K(1-p_\theta(x))^{K-1}
\right].
\end{equation}

A practical plug-in estimator is:
\begin{equation}
\hat{g}_{\BDRL}(x)
=
\hat{w}_{\BDRL}(\hat{p}(x);x)
\left[
\frac{1}{N}\sum_{i=1}^{N}r_i S_i
\right],
\label{eq:bdrl-plugin}
\end{equation}
where
\begin{equation}
\hat{w}_{\BDRL}(\hat{p}(x);x)
=
\E_{K\sim q_{\mathrm{dep}}(K\mid x)}
\left[
K(1-\hat{p}(x))^{K-1}
\right].
\end{equation}
If \(q_{\mathrm{dep}}\) has finite support \(\mathcal{K}\), then:
\begin{equation}
\hat{w}_{\BDRL}(\hat{p}(x);x)
=
\sum_{k\in\mathcal{K}}
q_{\mathrm{dep}}(k\mid x)
k(1-\hat{p}(x))^{k-1}.
\label{eq:finite-support-weight}
\end{equation}

\paragraph{Leave-one-out variant.}
To reduce bias from using the same samples to estimate both \(\hat{p}\) and the policy-gradient term, one can use a leave-one-out pass-rate estimate:
\begin{equation}
\hat{p}_{-i}(x)
=
\frac{1}{N-1}
\sum_{j\neq i}r_j.
\end{equation}
Then:
\begin{equation}
\hat{g}_{\BDRL}^{\mathrm{LOO}}(x)
=
\frac{1}{N}
\sum_{i=1}^{N}
r_i
\hat{w}_{\BDRL}(\hat{p}_{-i}(x);x)
S_i.
\label{eq:bdrl-loo}
\end{equation}
This estimator separates the scored rollout from the other rewards used to estimate its weight. Nonlinear estimation of that weight can still introduce finite-sample bias; leave-one-out separation alone does not make this estimator unbiased. The completed experiments use the centered plug-in form below, not this leave-one-out variant.

\subsubsection{Advantage Form}

For implementation in standard RLVR pipelines, it is convenient to write \BDRL as a weighted advantage estimator. Let:
\begin{equation}
\bar{r}(x)
=
\frac{1}{N}
\sum_{i=1}^{N}r_i.
\end{equation}
Define the \BDRL prompt weight:
\begin{equation}
\omega_{\BDRL}(x)
=
\sum_{k\in\mathcal{K}}
q_{\mathrm{dep}}(k\mid x)
k(1-\bar{r}(x))^{k-1}.
\end{equation}
A centered plug-in advantage form is:
\begin{equation}
A_i^{\BDRL}
=
\omega_{\BDRL}(x)
\left(r_i-\bar{r}(x)\right).
\label{eq:bdrl-advantage}
\end{equation}
The corresponding policy-gradient update is:
\begin{equation}
\hat{g}_{\BDRL}^{\mathrm{adv}}(x)
=
\frac{1}{N}
\sum_{i=1}^{N}
A_i^{\BDRL}
\grad \log \pi_\theta(z_i\mid x).
\label{eq:bdrl-adv-gradient}
\end{equation}

This form differs from \GRPO primarily in the normalization rule. \GRPO normalizes rewards by the empirical standard deviation within a group. \BDRL instead scales the centered group reward by a weight motivated by the deployment objective. Finite-group centering, nonlinear plug-in weights and the trainer's clipped proximal loss mean that the implemented update is not an unbiased estimator of the population gradient. An all-identical-reward group has zero centered advantage.

\section{Budget Distributions and Extensions}
\label{app:budget-examples}

The examples and extensions below describe possible inference policies,
not additional experiments. The evaluated budget distributions are
specified in Section~5.1; the remaining examples are illustrative only.

\subsection{Low-Latency Chat}

A low-latency chat product may use:
\begin{equation}
q_{\mathrm{dep}}(1)=0.90,\quad
q_{\mathrm{dep}}(2)=0.10.
\end{equation}
The objective is:
\begin{equation}
J_{\BDRL}
=
0.90\E_x[\passat{1}(x)]
+
0.10\E_x[\passat{2}(x)].
\end{equation}
This remains close to expected-reward RL, but still accounts for occasional retries.

\subsection{Code Generation with Unit Tests}

A code-generation system may use:
\begin{equation}
q_{\mathrm{dep}}(1)=0.30,\quad
q_{\mathrm{dep}}(3)=0.30,\quad
q_{\mathrm{dep}}(5)=0.25,\quad
q_{\mathrm{dep}}(10)=0.15.
\end{equation}
This distribution reflects the fact that many coding tasks can afford multiple attempts because unit tests provide an automatic verifier.

\subsection{High-Value Reasoning}

For high-value mathematical reasoning or theorem proving:
\begin{equation}
q_{\mathrm{dep}}(8)=0.30,\quad
q_{\mathrm{dep}}(16)=0.30,\quad
q_{\mathrm{dep}}(32)=0.25,\quad
q_{\mathrm{dep}}(64)=0.15.
\end{equation}
This example places more probability mass on larger attempt budgets.

\subsection{Discrete Mixture Over Budgets}

Many systems use a small set of possible budgets. For example:
\begin{equation}
\mathcal{K}=\{1,2,4,8\}.
\end{equation}
The distribution might be:
\begin{equation}
q_{\mathrm{dep}}(1)=0.50,\quad
q_{\mathrm{dep}}(2)=0.25,\quad
q_{\mathrm{dep}}(4)=0.15,\quad
q_{\mathrm{dep}}(8)=0.10.
\end{equation}
Then the objective is:
\begin{equation}
J_{\BDRL}
=
0.50\E_x[\passat{1}(x)]
+
0.25\E_x[\passat{2}(x)]
+
0.15\E_x[\passat{4}(x)]
+
0.10\E_x[\passat{8}(x)].
\end{equation}
This gives a direct training target for systems where most requests are low-latency but some receive additional test-time compute.

\subsection{Query-Dependent Budget Distribution}

In many deployments, the budget depends on the prompt:
\begin{equation}
q_{\mathrm{dep}}(K\mid x).
\end{equation}
For example, \(q_{\mathrm{dep}}\) may assign larger \(K\) to prompts with available verifiers, high user value, or high estimated difficulty. A simple parameterization is:
\begin{equation}
q_{\mathrm{dep}}(K\mid x)
=
q_{\mathrm{dep}}(K\mid c(x)),
\end{equation}
where \(c(x)\) is a context variable such as task type:
\begin{equation}
c(x) \in
\{
\text{chat},
\text{math},
\text{code},
\text{agent},
\text{theorem proving}
\}.
\end{equation}

\subsection{Cost-Regularized Budgets}

If test-time sampling has cost, a system may choose budgets to optimize utility minus cost:
\begin{equation}
U(K,x)
=
\passat{K}(x)-\lambda C(K),
\end{equation}
where \(C(K)\) is the cost of generating and verifying \(K\) samples. If the deployed system samples \(K\) from a cost-aware policy, \BDRL can train directly against that induced distribution. Alternatively, one can define a cost-aware objective:
\begin{equation}
J_{\BDRL\text{-}C}(\theta)
=
\E_x
\E_{K\sim q(K\mid x)}
\left[
\passat{K}(x)-\lambda C(K)
\right].
\end{equation}
When \(q(K\mid x)\) is fixed, the cost term does not affect gradients with respect to \(\theta\). When \(q\) is learned or model-dependent, cost-aware budget selection becomes part of the training problem.

\subsection{Relation to Adaptive Inference}

Some inference systems adaptively sample until success or until a maximum budget is reached. In verifier-based settings, the system may stop once a correct candidate is found. If the maximum budget is \(K_{\max}\), then the probability of success remains:
\begin{equation}
\passat{K_{\max}}(x)
=
1-(1-p_\theta(x))^{K_{\max}}.
\end{equation}
The expected number of samples used is:
\begin{equation}
\E[T\mid x]
=
\sum_{t=1}^{K_{\max}}
\Prob(T\geq t)
=
\sum_{t=1}^{K_{\max}}
(1-p_\theta(x))^{t-1}.
\end{equation}
Thus, adaptive inference can be incorporated by extending \BDRL to optimize success subject to expected cost:
\begin{equation}
J_{\mathrm{adaptive}}(\theta)
=
\E_x
\left[
\passat{K_{\max}}(x)
-
\lambda
\sum_{t=1}^{K_{\max}}
(1-p_\theta(x))^{t-1}
\right].
\end{equation}
This extension is especially relevant for code and theorem proving, where verification can stop early after a passing solution is found.

\subsection{Learning the Budget Policy}

In this paper, \(q_{\mathrm{dep}}(K\mid x)\) is treated as fixed. A natural extension is to learn the budget policy jointly with the model. For example, one can introduce a budget allocator \(a_\phi(K\mid x)\) and optimize:
\begin{equation}
\max_{\theta,\phi}
\E_x
\E_{K\sim a_\phi(K\mid x)}
[
\passat{K}(x)-\lambda C(K)
].
\end{equation}
This would allow the system to learn which prompts deserve more test-time compute.

\subsection{Beyond Independent Sampling}

The current \BDRL formulation assumes independent samples. Future work should extend the objective to structured test-time search, including tree search, iterative self-correction, tool-augmented agents, and multi-turn repair. In such settings, \(\passat{K}\) should be replaced with the success probability of the actual inference algorithm after \(K\) units of compute.

\subsection{Continuous Rewards}

For continuous rewards, the analogue of \(\passat{K}\) is the expected utility of the best or selected candidate among \(K\) samples:
\begin{equation}
U_K(x)
=
\E_{z_1,\dots,z_K}
\left[
u(x,z_1,\dots,z_K)
\right].
\end{equation}
A continuous-reward version of \BDRL would optimize:
\begin{equation}
J(\theta)
=
\E_x
\E_{K\sim q_{\mathrm{dep}}(K\mid x)}
[
U_K(x)
].
\end{equation}
This could apply to preference models, reward models, and tasks where correctness is not binary.

\section{Experimental Setup and Evaluation}
\label{app:experimental-setup}

\subsection{Mathematics}
\label{sec:experimental-setup}

The starting checkpoints are:
\begin{itemize}[leftmargin=1.5em, topsep=3pt, itemsep=1pt]
  \item \texttt{HuggingFaceTB/SmolLM2-360M-Instruct}
  \item \texttt{Qwen/Qwen3-1.7B-Base}
  \item \texttt{Qwen/Qwen3-4B-Base}
\end{itemize}
SmolLM2 trains on GSM8K and is evaluated on 1209 GSM8K-Platinum questions.
The Qwen3-1.7B and Qwen3-4B models train on the author-released POLARIS-53K data and are evaluated
on AIME 2025 (30 questions), BeyondAIME (100), MATH-500 (500) and Minerva (272).
Full MATH-500 includes two disclosed exact-normalized POLARIS training overlaps
(indices 80 and 285); it is not strictly training-disjoint. Pretraining exposure is
unknown; no contamination-free claim is made.

\begin{table}[!htbp]
\centering
\small
\caption{Recorded mathematics training configuration. \(N\) is generated answers per
training prompt; \(K\) defines the objective and is not the evaluation budget \(k\).}
\label{tab:training-setup}
\begin{tabular}{lrr}
\toprule
Setting & SmolLM2 / GSM8K & Qwen / POLARIS \\
\midrule
Prompts per update & 256 & 256 \\
Training answers per prompt, \(N\) & 128 & 16 \\
Evaluated optimizer update & 1500 & 1000 \\
Learning rate & \(10^{-5}\) & \(10^{-6}\) \\
Prompt / response token caps & 512 / 2048 & 1024 / 4096 \\
Actor microbatch per GPU & 16 & 4 \\
Training temperature & 1.0 & 1.0 \\
Fixed BDRL budgets & 64 and 128 & 8 and 16 \\
\bottomrule
\end{tabular}
\end{table}

Each mathematics study compares Base (update 0), \GRPO, \MaxRL, the two fixed-\(K\)
BDRL policies, and a mixture with \(K=(1,2,5)\) and probabilities
\((0.5,0.3,0.2)\). The mixture is an illustrative budget law, not measured
customer traffic. The released MaxRL implementation uses centered group reward
divided by group mean plus \(10^{-6}\); the harmonic expansion in
Section~\ref{sec:comparison-maxrl} is its objective-level interpretation,
not a claim that the trainer explicitly enumerates infinitely many budgets.
BDRL uses Algorithm~\ref{alg:bdrl}'s plug-in advantages within the same trainer.

Recorded mathematics training hardware is 32 H100 GPUs per Qwen policy. SmolLM2 uses
16 H100s for GRPO/mixture, 32 for MaxRL/K64, and 128 for K128.
These are not equal-GPU-hour comparisons. Differences in training execution
and geometry are potential experimental confounds. The GSM mixture is
evaluated from its step-1500 inference model; complete training-termination
records are unavailable.

Mathematics evaluation uses temperature 0.6, top-p 0.95 and disabled top-k filtering.
Response caps are 2048 tokens for SmolLM2 and 4096 for Qwen. Each policy has
a complete saved pool of \(n=1024\) answers per GSM question, \(4096\) for
AIME/BeyondAIME, or \(2048\) for MATH-500/Minerva. Scores reuse the original
binary grades from the math verifier, including configured response-length
reward zeroing. They do not independently regrade responses or verify every
reasoning step. Evaluation-pool completeness and duplication checks were
performed; such checks do not prove independent random sampling.

For question \(i\), with \(c_i\) saved successes among \(n\) answers, we use
the standard finite-pool estimator \citep{chen2021evaluating}:
\begin{equation}
\widehat{\passat{k}}
=
\frac{1}{M}\sum_{i=1}^{M}
\left[1-\frac{\binom{n-c_i}{k}}{\binom{n}{k}}\right],
\qquad 1\leq k\leq n.
\label{eq:finite-pool-evaluation}
\end{equation}
The numerator is zero when \(n-c_i<k\). At \(k=n\), this is observed pool
coverage, not a population ceiling. We report percentages, never extrapolate
beyond \(n\), and distinguish the evaluation estimator from the biased
training-gradient approximation.

\subsection{Coding}
\label{app:coding-setup}

For coding, we train \texttt{Qwen/Qwen3.5-9B-Base} on 2,048 frozen,
deduplicated TACO training-split problems and evaluate on 131 LiveCodeBench
(LCB) v6 problems dated February 1 through April 30, 2025
\citep{jain2024livecodebench}, not reused as RL training problems.
All seven trained coding policies are evaluated at update 256:
GRPO, MaxRL, BDRL-K64, the \(K=(1,2,5)\) mixture, and the
equal-weight mixtures on \(\{8,16\}\), \(\{16,32\}\) and
\(\{8,16,32\}\). For the original four policies, training uses
eight prompts and 64 programs per prompt per update (131,072 nominal training programs), learning rate
\(10^{-6}\), and 16 H100 80GB GPUs per arm. There is no
evaluation-based checkpoint selection. Evaluation uses the official
text-only prompt template, temperature 0.6, top-p 0.95, disabled top-k,
a 4,096-token response cap, and two H100 80GB GPUs per policy.
Each policy is evaluated on all 128 programs per problem (16,768 total)
against the complete public and private suites, comprising 5,198 cohort
test cases. Sample identities and complete program/grade pools were
checked without resampling; correct at-cap programs are not forced to zero.

\section{Mathematics Curves and Further Analysis}
\label{app:math-results}

The full mathematics \(\passat{k}\) tables are in the main Results section
(Tables~\ref{tab:gsm-results}--\ref{tab:qwen17b-results}).
This appendix provides pass@k curves and additional analysis.

\subsection{SmolLM2: Single-Answer and High-Budget Trade-offs}
\label{sec:gsm-results}

BDRL-K64 reaches 96.44\% observed coverage at 1024 attempts versus
67.74\% for our MaxRL, but its single-answer accuracy is 19.33\% versus
30.94\%. The original Base already covers 94.46\% of questions at 1024
attempts despite only 6.84\% pass@1. Thus the large high-budget difference
from our MaxRL should not be read as an equally large improvement over Base:
K64's Base-relative coverage gain is 1.99 percentage points.
K128 reaches 96.28\%, not a monotone improvement over K64.
The low-budget mixture has 30.90\% pass@1 but only 55.75\% pass@1024.

\begin{figure}[!htbp]
\centering
\includegraphics[width=\linewidth]{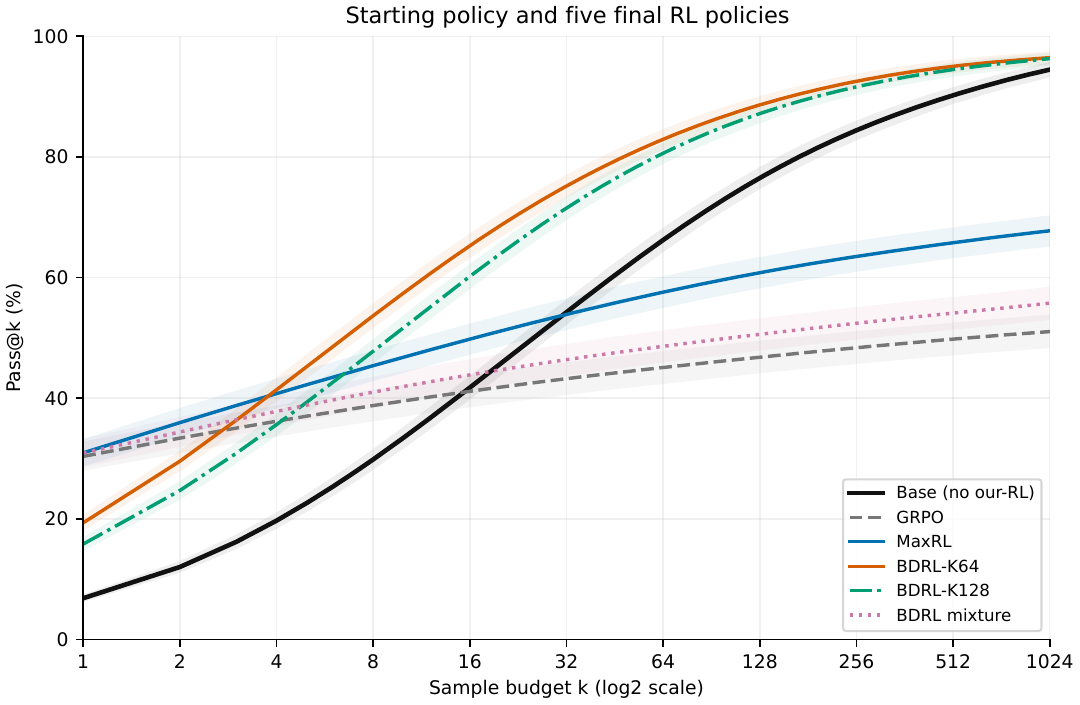}
\caption{SmolLM2 six-policy pass@k curves from the full evaluation pools.
Base is a separate reference. High-budget fixed BDRL and the low-budget
mixture exhibit different trade-offs; the plot does not measure textual
diversity or establish an objective-only causal effect.}
\label{fig:gsm-results}
\end{figure}

\subsection{Qwen3-4B: Gains Depend on Benchmark and Budget}
\label{sec:qwen4b-results}

On AIME, K8 reaches 90.00\% at \(k=4096\) versus MaxRL's 83.33\%, but
starts below it at \(k=1\) (19.03\% versus 20.82\%). K16 reaches 87.00\%
on BeyondAIME at 4096 attempts versus 75.00\% for MaxRL. At \(k=2048\),
K8 reaches 73.53\% on Minerva versus 69.49\% for MaxRL; K16 reaches
99.80\% on full MATH-500 versus 98.80\%. These are single-run point
estimates. The mixture does not exceed MaxRL anywhere in the observed
AIME, BeyondAIME or MATH-500 budget ranges.

\begin{figure}[!htbp]
\centering
\includegraphics[width=\linewidth]{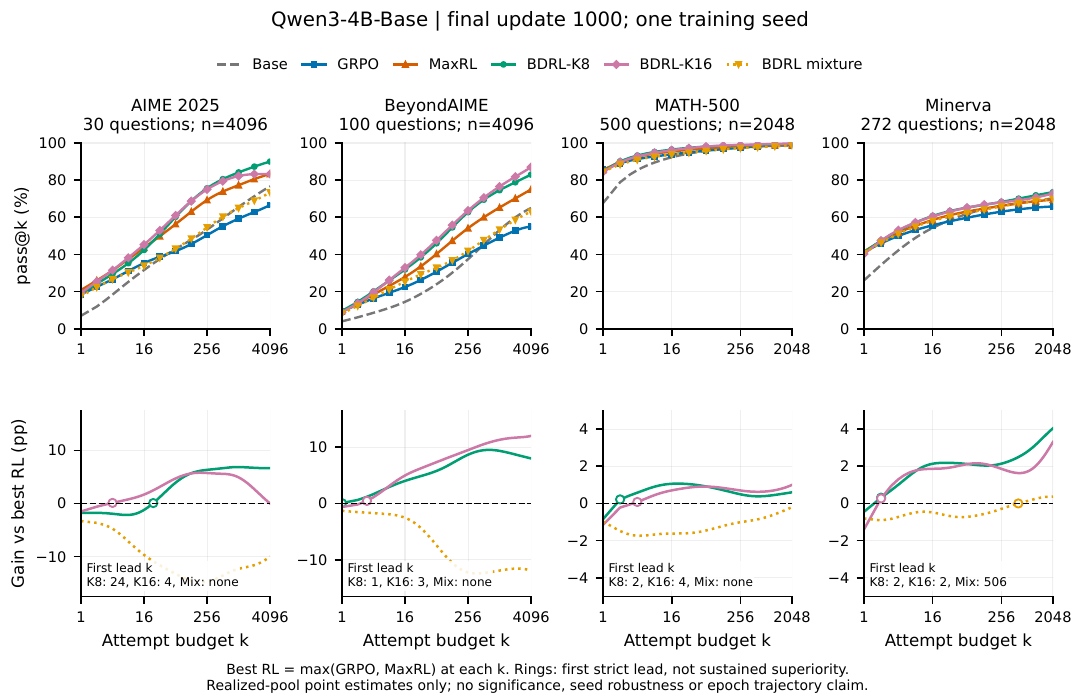}
\caption{Qwen3-4B on all four benchmarks. Top: six-policy pass@k point
estimates; bottom: each BDRL policy minus
\(\max(\mathrm{GRPO},\mathrm{MaxRL})\) at the same \(k\), in percentage
points. This pointwise reference envelope is descriptive, not another
trained policy. Base is visible separately. Rings mark first strict leads,
not significant or necessarily sustained wins. Gain-axis limits are
dataset-specific and shared with Figure~\ref{fig:qwen17b-results}.}
\label{fig:qwen4b-results}
\end{figure}

\FloatBarrier
\subsection{Qwen3-1.7B Results}
\label{app:qwen17b}

Table~\ref{tab:qwen17b-results} retains all four benchmarks and the Base
reference. On AIME at 4096 attempts, Base reaches 80.00\%, above the
best trained policy's 73.33\%; a gain over an RL baseline is therefore not
necessarily a gain over the starting model.

\begin{figure}[!htbp]
\centering
\includegraphics[width=\linewidth]{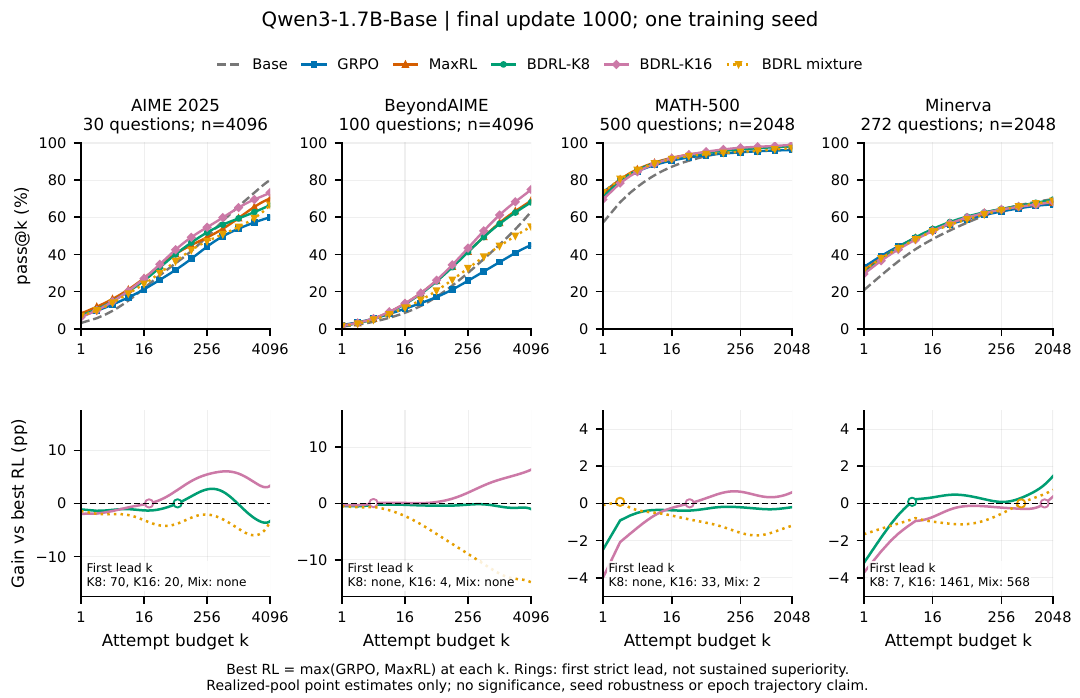}
\caption{Qwen3-1.7B pass@k curves and BDRL gains over the pointwise stronger
GRPO/MaxRL reference. Colors, axes and first-lead rings follow
Figure~\ref{fig:qwen4b-results}. The AIME K8 lead is temporary; the
mixture does not generally win. These are one-training-seed point estimates,
not established crossing thresholds.}
\label{fig:qwen17b-results}
\end{figure}

\section{Budget-Dependent Comparisons}
\label{app:budget-comparisons}

\subsection{Where BDRL Starts, and Stops, Leading}
\label{sec:crossovers}

We compare each BDRL curve to the stronger of our GRPO and MaxRL at each
integer budget. A strict lead exceeds \(10^{-10}\) percentage points;
ties are not wins. Table~\ref{tab:crossovers} retains every winning range.
``None'' means no strict lead on the supported grid, not missing data.
The first positive budget and a lead sustained through \(n\) are different.
This RL reference excludes Base. For example, on Qwen3-1.7B AIME at 4096
attempts, Base reaches 80.00\%, above K16's 73.33\% even though K16
exceeds our MaxRL's 70.00\%.

\begin{table}[!htbp]
\centering
\small
\caption{Inclusive integer-budget ranges where BDRL exceeds both RL
baselines. A lone 2 is a lead only at \(k=2\). These are descriptive
point-estimate ranges, not statistically established thresholds.}
\label{tab:crossovers}
\begin{tabular}{llrrr}
\toprule
Model & Benchmark & BDRL-K8 & BDRL-K16 & Mixture \\
\midrule
1.7B & AIME 2025 & 70--980 & 20--4096 & None \\
1.7B & BeyondAIME & None & 4--4096 & None \\
1.7B & MATH-500 & None & 33--2048 & 2 \\
1.7B & Minerva & 7--2048 & 1461--2048 & 568--2048 \\
4B & AIME 2025 & 24--4096 & 4--4095 & None \\
4B & BeyondAIME & 1--4096 & 3--4096 & None \\
4B & MATH-500 & 2--2048 & 4--2048 & None \\
4B & Minerva & 2--2048 & 2--2048 & 506--2048 \\
\bottomrule
\end{tabular}

\end{table}

For Qwen3-1.7B AIME, K8 leads only at \(k=70\)--980, then loses that
lead. Qwen3-4B AIME K16 leads at \(k=4\)--4095 but ties at 4096.
The 1.7B results also show no K8 lead on BeyondAIME or MATH-500.
The complete 1.7B scores are in Table~\ref{tab:qwen17b-results}, with
curves in Appendix~\ref{app:qwen17b}.
These exceptions preclude a claim that all BDRL policies win after a single
crossover.

\begin{figure}[!htbp]
\centering
\includegraphics[width=\linewidth]{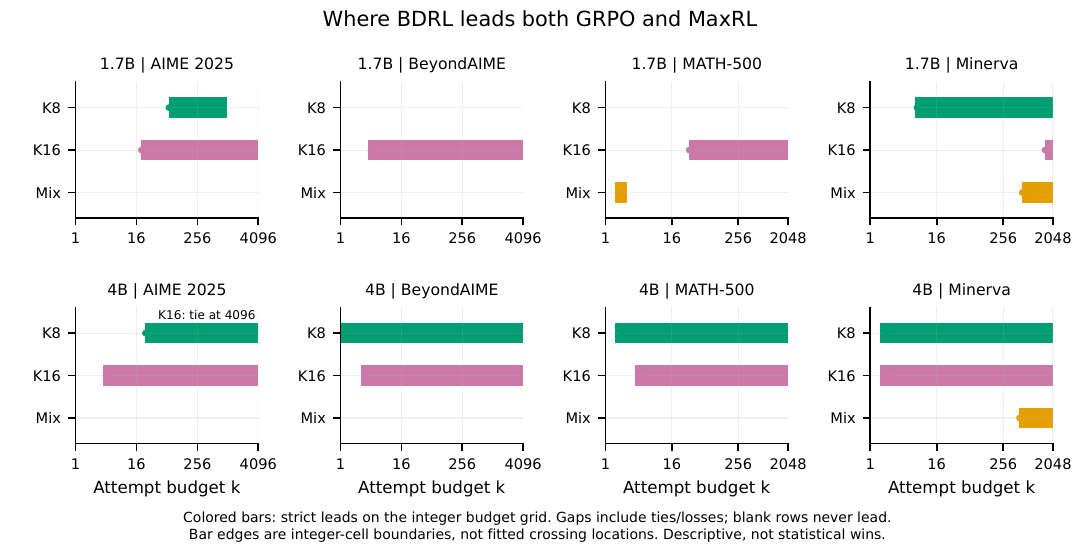}
\caption{Observed winning-budget ranges relative to both GRPO and MaxRL.
Bar edges represent integer-cell boundaries on a log axis, not fitted
crossing locations. Blank rows never lead; gaps include ties and losses.
The Qwen3-4B AIME K16 endpoint tie is explicitly marked.}
\label{fig:winning-ranges}
\end{figure}

We compare Qwen3-4B BDRL-K16 and BDRL-K8 separately with MaxRL on
AIME 2025, and the 1/2/5 mixture with MaxRL on LiveCodeBench.
To estimate how sensitive each score difference is to the choice of
evaluation problems, we use a paired bootstrap. We draw 10,000 samples
of problems with replacement, each the size of the benchmark. Each time
a problem is drawn, we retain its scores under both the BDRL policy and
MaxRL so that their difference is computed on the same mix of problems.
We use the resulting
distribution to estimate a 95\% confidence interval (CI) for each
difference. These intervals reflect variation across problems with the models
and generated answers held fixed; they are not adjusted for comparisons
across budgets. For LiveCodeBench, we use resampling seed 2.

On AIME 2025, Qwen3-4B BDRL-K16 first exceeds both RL baselines at
\(k=4\), but its lead over MaxRL is only \(0.106\) percentage points
(CI: \([-3.721,+3.338]\)). For BDRL-K8 at
\(k=24\), the lead over MaxRL is \(0.072\) percentage points
(CI: \([-5.909,+5.476]\)). Both intervals include zero, so neither
comparison establishes a lead over MaxRL at the stated budget. The
intervals describe score differences at fixed budgets, not crossover locations.

\subsection{Reference-Paper Gap and Training Horizon}
\label{sec:paper-reconciliation}

At \(k=(1,16,128,1024)\), the reference MaxRL paper reports GSM scores
\((33.2,60.3,75.0,83.4)\%\) \citep{tajwar2026maxrl}; ours are
\((30.94,49.79,60.80,67.74)\%\). This is not a matched reproduction.
Our MaxRL implementation uses the released advantage normalization, loss
and training dispatch; this does not establish that the remaining
experimental conditions match the reference study.

\begin{table}[!htbp]
\centering
\small
\caption{Reported paper horizons versus released example ceilings and our
evaluated checkpoints. Uncapped conversions use whole batches before
filtering and are approximate, not verified author-run lengths.}
\label{tab:training-horizon}
\begin{tabular}{lrrrr}
\toprule
Study & Paper updates & Example epochs & Example updates & Our update \\
\midrule
GSM8K & 1500 & 200 & 5800 & 1500 \\
POLARIS & 1000 & 5 & 1040 & 1000 \\
\bottomrule
\end{tabular}
\end{table}

Our GSM configuration has 29 batches per epoch, but an explicit
1500-update cap overrides its 200-epoch ceiling. The paper also reports
1500 updates. The released example's 200-epoch ceiling does not establish that
the reference experiment ran longer than 1500 updates.
The performance gap remains unresolved. Hardware (paper: eight GH200s),
microbatches, data order, dependencies, exact revisions and recovery/sampling
history remain unmatched or incompletely established. Approximate digitized
Qwen paper curves are not used in our numerical tables or crossover analysis.

\section{LiveCodeBench Pass@k Sweep and Uncertainty}
\label{app:coding-results}

\begin{table}[!htbp]
\centering
\small
\setlength{\tabcolsep}{3pt}
\caption{Fine-grained LiveCodeBench pass@k sweep (\%) for the original
five policies, including the 1/2/5 mixture. Column numbers are evaluation budgets
\(k\) for pass@k. Base is update 0; trained policies are update 256.
For all policies, \(U=0.5\,\passat{1}+0.3\,\passat{2}+0.2\,\passat{5}\).
All cells use the complete 131-by-128 original pools.}
\label{tab:lcb-results}
\begin{tabular}{lrrrrrrrrrr}
\toprule
Method & 1 & 2 & 4 & 5 & 8 & 16 & 32 & 64 & 128 & \(U\) \\
\midrule
Base & 27.80 & 31.42 & 33.95 & 34.61 & 35.85 & 37.59 & 39.51 & 41.87 & 45.04 & 30.25 \\
GRPO & \underline{44.08} & 47.95 & 51.07 & 51.98 & 53.71 & 55.89 & 58.02 & 60.40 & 63.36 & 46.82 \\
MaxRL & 43.99 & \textbf{51.09} & \textbf{55.91} & \textbf{57.12} & \textbf{59.38} & \textbf{62.52} & \textbf{65.70} & \textbf{68.88} & \textbf{71.76} & \textbf{48.75} \\
BDRL-K64 & 39.80 & 46.85 & 52.06 & 53.50 & \underline{56.40} & \underline{60.60} & \underline{64.57} & \underline{68.15} & \textbf{71.76} & 44.65 \\
BDRL-Mixture & \textbf{46.03} & \underline{49.90} & \underline{52.67} & \underline{53.56} & 55.54 & 58.45 & 60.89 & 62.80 & \underline{64.89} & \underline{48.70} \\
\bottomrule
\end{tabular}

\end{table}

\subsection{LiveCodeBench Policy Comparisons}
\label{app:paired-intervals}

In Table~\ref{tab:lcb-results}, the 1/2/5 mixture has the highest pass@1
point estimate (46.03\%), but its paired difference from MaxRL is
\(+2.05\) percentage points (pp; CI: \([-0.67,4.51]\)); an improvement
over MaxRL is not established.
At pass@128, MaxRL and BDRL-K64 both reach 71.76\%, versus the
mixture's 64.89\%; the mixture-minus-MaxRL difference is
\(-6.87\) pp (CI: \([-12.21,-2.29]\)). Their mixture utilities are nearly
equal (48.70\% and 48.75\%), with paired difference
\(-0.05\) pp (CI: \([-2.69,2.30]\)). This interval establishes neither an
advantage for the matched mixture nor equivalence to MaxRL.
Substantial truncation and incomplete training records for the first
64 updates of MaxRL and BDRL-K64 limit interpretation. Full GPU-hour
measurements are unavailable, so no compute-efficiency claim is made.

\section{Additional Limitations}
\label{app:limitations}

The fixed budget law can become stale as latency requirements, user behavior
or infrastructure change. Independent samples and binary rewards do not
model sequential search or richer utilities; the prompt-dependent,
learned, cost-adaptive and other extensions in
Appendix~\ref{app:budget-examples} remain unvalidated.
Estimates condition on observed pools and original grades.
Decoding differences, regrading and independence limits, sample sizes,
training overlaps and execution confounds are detailed in
Appendices~\ref{app:experimental-setup}--\ref{app:coding-results}.
No training-seed-robust superiority, infinite-budget coverage,
textual-diversity mechanism, or objective-only causal gain is established.

\end{document}